\documentclass{article}
\usepackage[a4paper,margin=2cm]{geometry}
\usepackage{graphicx}
\usepackage{mathtools}
\usepackage{amsmath}
\usepackage{amsfonts}
\usepackage{amssymb}
\usepackage{cancel}
\usepackage[ruled,vlined]{algorithm2e}
\usepackage{bm}
\usepackage{abstract}
\usepackage[numbers,square]{natbib}
\usepackage[colorlinks=true,urlcolor=blue,citecolor=blue,linkcolor=blue]{hyperref}
\usepackage{charter}

\newcommand{\parent}[1]{\mathrm{parent}(#1)}
\newcommand{\clip}[1]{\mathrm{clip}(#1)}

\title{FlexIK: a fast, flexible, and differentiable solver\\for whole-body inverse kinematics}
\author{
  Sibo Wang-Chen and Pavan Ramdya\\
  {\normalsize
  \href{mailto:wcsb@proton.me}{wcsb@proton.me},
  \href{mailto:pavan.ramdya@epfl.ch}{pavan.ramdya@epfl.ch}}\\[2pt]
  {\normalsize Neuroengineering Laboratory, EPFL. Lausanne, Switzerland.}
}
\begin{document}

\maketitle

\begin{abstract}
    \normalsize
    We present FlexIK, an inverse kinematics library that solves for joint states across the whole body to best match observed keypoint positions. FlexIK provides practical features such as favoring more natural poses and smooth movements, allowing variable weights for different keypoints, tolerating partial observations, and accepting projected 2D keypoint positions when 3D keypoint positions are unavailable. FlexIK has low latency and high throughput, making it suitable for both real-time applications and \textit{post hoc} data analysis pipelines. FlexIK is differentiable near the solution, allowing it to be used in pose estimation pipelines to introduce a loss term that encourages biomechanically plausible pose predictions. FlexIK is implemented in Rust and comes with Python and C++ bindings; the Python binding also provides a PyTorch module for differentiable inverse kinematics.

    \vspace{0.5em}
    \noindent \textbf{Code:} \href{https://github.com/NeLy-EPFL/FlexIK}{https://github.com/NeLy-EPFL/FlexIK}
    
    \noindent \textbf{Documentation:} \href{https://nely-epfl.github.io/FlexIK/}{https://nely-epfl.github.io/FlexIK/}
\end{abstract}

\section{Introduction}

Inverse kinematics (IK) is the process of computing the joint states (e.g., angles) needed to place body keypoints at their observed locations. It is a critical step in the study of body movements across many disciplines including biomechanics, neuroscience, and robotics. In its narrow definition, IK's objective is only to correctly place the end effector (e.g., a hand) at its observed position and orientation. \cite{Siciliano2009} However, real-world motion capture (MoCap) data of moving animals or robots often suffers from noisy keypoint predictions and complex body models that are not fully constrained by observations. This motivated a re-formulation of IK as a regularized optimization problem. A variety of tools in robotics and biomechanics offer solutions to this problem, including RBDL \cite{rbdl}, Pinocchio \cite{pinocchio}, KDL \cite{kdl}, and neuromechanical modeling frameworks such as OpenSim \cite{opensim}. One of these tools was our previous work, SeqIKPy \cite{seqikpy}, which first treats proximal keypoints as end effectors, solves IK, and iteratively extends to more distal keypoints. However, this sequential approach requires a separate optimization loop at each level, making the solver less efficient. Moreover, this method still treats kinematic chains independently and attaches them to the root after they have each been solved. This under-utilizes an opportunity to constrain the root state, especially its rotation, from the kinematic chains extending from it. This gap comes with a significant consequence: as keypoints on the root body tend to be closer together, rotation estimation from these keypoints alone can be unreliable because they provide only a short lever arm about the axes of rotation. Finally, processing larger datasets and deploying IK in real-time experimental pipelines demand low latency and high throughput, which calls for lean, targeted solvers with minimal dependencies and performance-oriented design.

These factors motivated us to develop FlexIK, a fast whole-body IK solver implemented in Rust. Compared to the basic IK formulation, FlexIK has the following features: First, all keypoints on any arbitrary kinematic tree are matched in one solve. Second, FlexIK can favor solutions that are closer to a predefined natural pose (including joint angles and an upright vector for the whole body) when observations alone provide insufficient constraints. Third, FlexIK can be configured to favor smoother movements over time in terms of both joint angles and base translation and orientation. Fourth, observations can be assigned variable weights reflecting the upstream keypoint tracker's confidence in position estimation. Fifth, FlexIK does not require all keypoints to be present at all times. Finally, when obtaining 3D keypoint positions is impossible, FlexIK can fit joint states based on their 2D projections. Importantly, these relaxed requirements do not change the fact that fitting body states from limited data is a fundamentally degenerate problem. Many joint configurations can still be equally consistent with the data. The design choices in FlexIK simply offer \textit{practical} heuristics that can partially address this ambiguity, especially in combination with deliberate experimental considerations such as careful camera placement.

In this technical report, we will explain the FlexIK algorithm and compare FlexIK with other solvers in two typical use cases: one fitting fruit fly kinematics to a biomechanical model (\autoref{fig:benchmarks}a) and one fitting human kinematics to a robotic model (\autoref{fig:benchmarks}b). We will also demonstrate FlexIK's ability to work with 2D observations. Finally, we will outline the limitations of FlexIK and the tasks that fall beyond its scope.

\section{Methods}

\subsection{Body configuration}

We represent the body as a kinematic tree containing $J$ joints, indexed $j=1\dots J$. Exactly one of the joints is the \textit{root joint}; every other joint $j$ has a \textit{parent joint}, which we denote as $\parent{j}$. Above the root joint sits an imaginary \textit{base frame}, indexed 0, which represents the pose of the whole body in world space. The base can be either \textit{freely floating} (i.e., with three translational and three rotational degrees of freedom) or \textit{fixed} (e.g., a robotic arm bolted to a table). We set $\parent{\rm root\ joint} = 0$ by definition.

Each joint $j$ has a fixed \textit{translational offset}, $\phi_j\in\mathbb{R}^3$, and a \textit{rotational offset}, $Q_j\in{\rm SO}(3)$\footnote{${\rm SO}(3)$ is the group of all rotations in the three-dimensional Euclidean space. A 3D rotation can be equivalently represented by rotation vectors, quaternions, and Euler angles, which we will use as is convenient henceforth.}. These represent the geometry of the rigid-body anatomical link from $\parent{j}$ to $j$. A joint can be articulated with multiple degrees of freedom (DOFs). The DOFs can be rotational (e.g., a joint on the human body), which we refer to as \textit{hinges}, or translational (e.g., a linear stage on a robotic arm), which we refer to as \textit{slides}. Let the list of DOFs at joint $j$ be $\mathbf{L}_j = [(j, 1) \dots (j, |\mathbf{L}_j|)]$, where the number of DOFs $|\mathbf{L}_j|$ has the range $0\leq |\mathbf{L}_j| \leq 6$ (at most 3 translational and 3 rotational DOFs). Note that the order of DOFs matters because 3D transformations do not commute. Each DOF $(j,d)$ has the following properties:
\begin{itemize}
    \item A unit axis $a_{j,d} \in \mathbb{R}^3$. For hinges, this is the rotational axis. For slides, this is the translational axis. The unit axis is expressed in the joint's local frame at the point where the DOF is applied (i.e., after $\phi_j, Q_j$ and all preceding DOFs at $j$).
    \item A neutral value $\mu_{j,d}$. This is an angle for hinges and a distance for slides.
    \item An optional range of motion $[q_{j,d}^{\rm min}, q_{j,d}^{\rm max}]$.
\end{itemize}
All DOFs on the entire kinematic tree can be concatenated into a single flat list in the order of joints. We denote the index in this flat list with $i = 1 \dots n$, where $n=\sum_j |\mathbf{L}_j|$ is the total number of DOFs. Henceforth, we will use the nested index $(j,d)$ and the equivalent flat index $i$ interchangeably as is convenient.

\subsection{State in DOF space}

The kinematic state is formulated as $x = (p_0, R_0, q)$, where $p_0 \in \mathbb{R}^3$ is the position of the base frame, $R_0 \in {\rm SO}(3)$ (which we express as a unit quaternion) is the rotation of the base frame, and $q \in \mathbb{R}^n$ is the vector of all DOF values. For fixed-base kinematic trees, $p_0 = 0$ and $R_0=I$ are held as constant. We skip this special case for notational simplicity.

The solver operates iteratively on small local increments $\delta x$, defined as
\begin{equation}
    \delta x = (\delta p_0, \delta \omega_0, \delta q) \in \mathbb{R}^{N}, \quad N=6+n.
    \label{eq:state_increment}
\end{equation}
Unlike the base rotation $R_0$, its increment $\delta \omega_0$ is expressed as a rotation vector (whose direction indicates the rotational axis and norm indicates the angle) expressed in the world frame. Let the exponential map ${\rm Exp}(\delta\omega)$ be the transform of a rotation vector into a quaternion, and let ${\rm Log}(R_0)$ be its inverse. At each solver iteration, the update to the kinematic state follows
\begin{equation}
    p_0 \leftarrow p_0 + \delta p_0, \quad
    R_0 \leftarrow {\rm Exp}(\delta\omega_0) R_0, \quad
    q_i \leftarrow \clip{q_i + \delta q_i,\ q_i^{\rm min},\ q_i^{\rm max}}.
    \label{eq:update_rule}
\end{equation}

\subsection{Observations in Euclidean space}
\label{sec:observations}

The aim of inverse kinematics is to identify the DOF-space state $x$ that best fit observed Euclidean-space joint positions (e.g., obtained through motion capture or pose estimation). For each snapshot in time (e.g., a video frame), FlexIK receives a set of keypoint \textit{observations}, $\mathcal{O}$. Each $o\in\mathcal{O}$ provides the position of a joint $j$. A weight (default 1) can be specified to adjust how much this observation should be taken into consideration by the solver (for example, this can be the confidence of the keypoint tracking model). The observed location can be given in either 2D (e.g., as directly seen from a camera) or 3D (e.g., after triangulation from multiple cameras). For each $o$, we denote the joint that it is associated with by $j_o$, the observed position by $y_o$, and the weight by $w_o$. FlexIK allows missing observations for a subset of the joints, in which case the solver makes a best attempt without this information.

A 2D observation $y_o\in\mathbb{R}^2$ is accompanied with a mapping $h_o: \mathbb{R}^3\rightarrow\mathbb{R}^2$ that describes how the observation is viewed. We implemented two projections: a pinhole camera and an orthographic view. The functions $h_o$ and their partial derivatives with respect to the 3D position $y_o^{\rm 3D}$ that project to them, i.e., $\partial h_o/\partial y_o^{\rm 3D}$, are defined in \autoref{app:2d_camera_projections}. For 3D observations $y_o\in\mathbb{R}^3$, $h_o: \mathbb{R}^3 \rightarrow \mathbb{R}^3$ is the identity. $\mathcal{O}$ can contain mixed 3D and 2D observations.

In the user-defined body specification, each joint can be optionally assigned a weight scaling factor $c_j^{\rm obs}$. This constant scales all observation weights on $j$, so the effective weight of an observation is $\hat w_o = c_j^{\rm obs}\,w_o$. This is practical because joints that are intrinsically harder to observe or less important can be assigned a low $c_j^{\rm obs}$, while $w_o$ can be adjusted per-frame if the observation is unreliable for transient reasons.

\subsection{Forward kinematics}
\label{sec:forward_kinematics}

Forward kinematics is the process of computing the 3D world position $p_j \in \mathbb{R}^3$ of each joint $j$ in world coordinates given a DOF-space state $x = (p_0, R_0, q)$, so they can be compared with the observations. To evaluate forward kinematics, we traverse the kinematic tree from the root in parent-before-child order. For each joint $j$, let $p_{j,d} \in \mathbb{R}^3, R_{j,d}\in {\rm SO}(3)$ be the position and orientation of the frame after applying its $d$-th DOF. In other words, $p_{j,d}, R_{j,d}$ define the frame on which the $(d+1)$-th DOF of $j$ is based (or, if $d=|\mathbf{L}_j|$, they define the frame on which $j$'s children are attached). Let $p_{j,\star}=p_{j,|\mathbf{L}_j|}$ and $R_{j,\star}=R_{j,|\mathbf{L}_j|}$ be the frame after all of $j$'s DOFs are applied. The base frame has no DOF, so $p_{0,\star}=p_0$ and $R_{0,\star}=R_0$.

To evaluate the position of each joint $j$, we first apply the fixed anatomical offset from $j$'s parent to $j$ (e.g., a bone):
\begin{equation}
    p_{j,0} = p_{\parent{j},\star} + R_{\parent{j},\star}\, \phi_j, \quad
    R_{j,0} = R_{\parent{j},\star}\, Q_j.
\end{equation}

Next, we apply the DOFs at $j$ in order. For $d=1\dots|\mathbf{L}_j|$, the world-frame axis of the DOF $v$ is given by $v_{j,d} = R_{j,d-1} a_{j,d}$, and the world-frame position that this DOF acts on is simply $p_{j,d-1}$. Therefore, to apply each DOF $d$,
\begin{align}
    p_{j,d} &= \begin{cases}
        p_{j,d-1}
            & \text{if $(j,d)$ is a hinge},\\
        p_{j,d-1} + q_{j,d}\,v_{j,d}
            & \text{if $(j,d)$ is a slide};
    \end{cases}\\
    R_{j,d} &= \begin{cases}
        R_{j,d-1}\,{\rm Exp}(q_{j,d}\,a_{j,d})
            & \text{if $(j,d)$ is a hinge},\\
        R_{j,d-1}
            & \text{if $(j,d)$ is a slide}.
    \end{cases}
\end{align}

We define position $p_j$ of joint $j$ as the location \textit{before} $j$'s own DOFs are applied, namely $p_j = p_{j,0}$. This matters only if $j$ has sliding DOFs.

\subsection{Keypoint Jacobian}
\label{sec:keypoint_jacobian}

Iterative optimization requires the Jacobian of $p_j$ with respect to an increment $\delta x$, which gives the direction in which $x$ should change in order to improve the optimization goal. Let $J_j = \frac{\partial p_j}{\partial \delta x} \in \mathbb{R}^{3\times N}$ be the Jacobian of joint $j$'s position with respect to a state increment.

Recall that $\delta x = (\delta p_0, \delta \omega_0, \delta q)$  and $N=n+6$ (\autoref{eq:state_increment}). First, let $J_{j[*,1:3]} \in \mathbb{R}^{3\times 3}$ be the contribution from $\delta p_0$\footnote{Let $[*]$ denote slicing over all entries along a dimension, and $[a:b]$ denote the $a$-th to the $b$-th entries along a dimension (inclusive).}. Translating the base shifts every keypoint equally, so
\begin{equation}
    J_{j[*,1:3]} = I_3.
\end{equation}

Next, let $J_{j[*,4:6]} \in \mathbb{R}^{3\times 3}$ be the contribution from $\delta \omega_0$. Rotating the base rotates every keypoint about $p_0$, so
\begin{equation}
    J_{j[*,3+u]} = e_u \times(p_j - p_0),
\end{equation}
where $u=1\dots3$, and $e_1, e_2, e_3$ are the $x, y, z$ unit vectors.

Finally, let $J_{j[*,7:N]}$ be the contribution from $\delta q$. Let $\mathcal{U}_j$ be the set of DOFs on all joints that are \textit{strict ancestors} of $j$ (these are the only state variables that can influence $p_j$). For DOF $(k,d)$ (equivalently $i$ in the flat vector),
\begin{equation}
    J_{j[*,6+i]} = \begin{cases}
        v_{k,d} \times (p_j - p_{k,d-1})
            & \text{if $i\in\mathcal{U}_j$ and $i$ is a hinge},\\
        v_{k,d}
            & \text{if $i\in\mathcal{U}_j$ and $i$ is a slide},\\
        0
            & \text{if $i\notin\mathcal{U}_j$}.
    \end{cases}
\end{equation}

Since a keypoint only depends on the six base dimensions and its upstream DOFs, $J_j$ is typically sparse. In our software implementation, only non-zero columns of $J_j$ are tracked for computational efficiency.

\subsection{Loss function and heuristic priors}

The main objective of inverse kinematics is to approximate the observed joint positions by actuating the DOFs on the kinematic tree. This can be framed as minimizing
\begin{equation}
    L_{\rm keypoints}(x) = \sum_{o\in\mathcal{O}} \hat w_o \lVert y_o - h_o(p_{j_o})\rVert^2,
\end{equation}
where the position $p_{j_o}$ solved by forward kinematics is a function of $x$.

In order to guide the solver toward a more plausible solution in case of missing or 2D-only observations, several heuristic priors can be configured. First, a \textit{DOF neutral prior} encourages the solver to find solutions where each DOF is close to its neutral position. This is implemented by minimizing a Tikhonov regularization term defined as
\begin{equation}
    L_{\rm DOF}(x) = \sum_{i=1}^n\lambda_{\rm DOF}\,c_{i}^{\rm dof}\,(\mu_i - q_i)^2,
\end{equation}
where $\lambda_{\rm DOF}$ is the neutral-DOF prior weight (set separately for slide and hinge DOFs) and a more granular weight $c_i^{\rm dof}$ can be set for each DOF on the body.

An \textit{upright prior} encourages the solver to find a solution where the body base is upright (i.e., favoring solutions where the base frame is upright compared to a world-frame upright vector $u_{\rm world,up}$). Let $u_{\rm body}$ be the base's \textit{up} axis in its local frame, so $R_0 u_{\rm body}$ is the body's \textit{up} vector in the world frame. Then, the minimization goal for this term is
\begin{equation}
    L_{\rm upright}(x) = \lambda_{\rm upright} \lVert u_{\rm world,up} - R_0\, u_{\rm body}\rVert^2.
\end{equation}

A \textit{DOF smoothness prior} favors smooth changes in DOF values over time. This is implemented by minimizing
\begin{equation}
    L_{\rm DOF}^{\rm smooth}(x) = \sum_{i=1}^n \lambda_{\rm DOF}^{\rm smooth}\,c_i^{\rm dof} (q_{i,{\rm prev}} - q_i)^2,
\end{equation}
where $\lambda_{\rm DOF}^{\rm smooth}$ is the global weight for the DOF smoothness prior (set separately for slide and hinge DOFs) and $q_{i,{\rm prev}}$ is the value of DOF $i$ at the previous snapshot (e.g., video frame).

Similarly, a \textit{base smoothness prior} favors less jitter in the base position and orientation over time. This is done by minimizing
\begin{equation}
    L_{\rm base}^{\rm smooth}(x) =
        \lambda_{\rm base,pos}^{\rm smooth} \lVert p_{0,{\rm prev}} - p_0\rVert^2 +
        \lambda_{\rm base,rot}^{\rm smooth} \lVert{\rm Log}(R_{0,{\rm prev}}\,R_0^\intercal)\rVert^2,
\end{equation}
where $\lambda_{\rm base,pos}^{\rm smooth}$ is the weight for base translational smoothness and $\lambda_{\rm base,rot}^{\rm smooth}$ is the weight for base rotational smoothness. ${\rm Log}$ converts a 3D rotation in quaternions to a rotation vector whose norm is the angle of rotation.

The final optimization objective is therefore
\begin{equation}
    L(x) = L_{\rm keypoints}(x) + L_{\rm DOF}(x) + L_{\rm upright}(x) + L_{\rm DOF}^{\rm smooth}(x) + L_{\rm base}^{\rm smooth}(x).
    \label{eq:optimization_objective}
\end{equation}

\subsection{Optimization}
\label{sec:optimization}

\paragraph{Shared residual form.}
We observe that every term $l$ in \autoref{eq:optimization_objective} has the form $l(x) = w\lVert t - f(x)\rVert^2$, where $w$ is a scalar weight, $t$ is a target, and $f(x)$ is a variable that is a function of DOF-space state $x$.

\paragraph{Gauss-Newton algorithm.}
Let $r = t - f(x)$ be the \textit{residual} and Jacobian $J_f=\partial f/\partial\delta x$. Let $x\oplus\delta x$ denote the update on $x$ as specified by \autoref{eq:update_rule}. We minimize the optimization objective using the Gauss-Newton algorithm, which uses a linear approximation
\begin{equation}
    f(x\oplus\delta x) \approx f(x) + J_f\,\delta x
    \label{eq:linear_assumption}
\end{equation}
when $\delta x$ is small. With this approximation, each term becomes
\begin{equation}
\begin{split}
    l(x\oplus\delta x)
      &= w\,\lVert t - f(x\oplus\delta x)\rVert^2\\ 
      &\approx w\,\lVert t - f(x) - J_f\,\delta x\rVert^2\\
      &= w\,\lVert r - J_f\,\delta x\rVert^2\\
      &= w(r^\intercal r + \delta x^\intercal J_f^\intercal J_f\,\delta x - 2\,\delta x^\intercal J_f^\intercal r),
\end{split}
\label{eq:expanded_approx_loss_term}
\end{equation}
and
\begin{equation}
    \frac{\partial l}{\partial \delta x}\Big\vert_x = 
    2w\,J_f^\intercal J_f\,\delta x - 2w J_f^\intercal r = 2wJ_f^\intercal(J_f\,\delta x - r).
\end{equation}

Setting $\frac{\partial l}{\partial \delta x} = 0$ at the minimum point and summing the terms, we can obtain an $A\,\delta x=b$ form:
\begin{equation}
    \sum_l wJ_f^\intercal(J_f\,\delta x - r) = 0
    \quad\Longrightarrow\quad
    \underbrace{\left(\sum_{l}wJ_f^\intercal J_f\right)}_{A\in \mathbb{R}^{N\times N}} \delta x
    = \underbrace{\sum_l wJ_f^\intercal r}_{b\in\mathbb{R}^N}.
    \label{eq:normal_equations}
\end{equation}

\paragraph{Concrete definitions following the shared residual form.}
We now define $w, r, J_f$ concretely for each term. Within $L_{\rm keypoints}$, each observation $o$ has weight $w=\hat w_o$, residual $r = y_o - h_o(p_{j_o})$, and the Jacobian
\begin{equation}
    J_f = \frac{\partial h_o(p_{j_o})}{\partial \delta x}
    = \left(\frac{\partial h_o}{\partial p}\bigg\vert_{p_{j_o}}\right) J_{j_o}.
\end{equation}
Note that $J_f\in\mathbb{R}^{3\times N}$ for 3D observations and $J_f\in\mathbb{R}^{2\times N}$ for 2D observations. The mapping $h_o$ is as defined in \autoref{sec:observations}, and $J_{j_o}$ is as defined in \autoref{sec:keypoint_jacobian}.

For $L_{\rm DOF}$, each DOF $i$ has weight $w=\lambda_{\rm DOF}\,c_{i}^{\rm dof}$ and residual $r=\mu_i - q_i$. The deviation from the neutral pose at $i$ is only influenced by $i$'s own value, so its $J_f\in\mathbb{R}^{1\times N}$ has $J_{f[1,6+i]}=1$ and is $0$ everywhere else.

For $L_{\rm upright}$, the weight is $w=\lambda_{\rm upright}$. The upright vector of the body in world frame is $R_0\,u_{\rm body}$, so the residual is $u_{\rm world,up} - R_0\,u_{\rm body}$. Since $R_0\,u_{\rm body}$ is not influenced by base translation or any DOF value, the Jacobian $J_f \in \mathbb{R}^{3\times N}$ has $J_{f[*,1:3]}=0$ and $J_{f[*,7:N]}=0$. An incremental base rotation $\delta\omega_0$ rotates the body upright vector by $\delta\omega_0\times(R_0 u_{\rm body})$, so $J_{f[*,3+u]}=e_u\times(R_0 u_{\rm body})$, where $u=1\dots3$ and $e_1, e_2, e_3$ are the $x, y, z$ unit vectors.

For $L_{\rm DOF}^{\rm smooth}$, each DOF $i$ has weight $w=\lambda_{\rm DOF}^{\rm smooth}\,c_i^{\rm dof}$ and residual $r=q_{i,{\rm prev}} - q_i$. The Jacobian is the same as $L_{\rm DOF}$, i.e. $1$ at $J_{f[1,6+i]}$ and $0$ everywhere else.

For the position term of $L_{\rm base}^{\rm smooth}$, the weight is $\lambda_{\rm base,pos}^{\rm smooth}$, and the residual is $p_{0,{\rm prev}} - p_0$. As only the base position can influence itself, $J_f\in\mathbb{R}^{3\times N}$ has $J_{f[*,1:3]}=I_3,\ J_{f[*,4:N]}=0$. For the rotation term, the weight is $\lambda_{\rm base,rot}^{\rm smooth}$, and the residual is $r={\rm Log}(R_{0,{\rm prev}}\,R_0^\intercal)$. Unlike the other terms, the residual here does not follow the form $t - f(x)$. Because the change in base orientation from the previous snapshot is small, we ignore its effect on the frame in which $\delta\omega_0$ acts. Applying $\delta\omega_0$ then subtracts approximately $\delta\omega_0$ itself from this orientation change, giving $J_{f[*,4:6]}=I_3$. Since base position and DOF values do not impact the base rotation, $J_f$ is $0$ everywhere else.

\paragraph{Damping.}
A deficiency of \autoref{eq:normal_equations} is that under certain conditions, $A$ can be near-singular and therefore cannot be safely decomposed. This can happen when some DOFs do not impact any keypoint at all (e.g., when too few keypoints are observed and the system is too underconstrained, or when multiple DOFs have nearly aligned axes). To address this issue, we add a Levenberg–Marquardt damping term to $A$:
\begin{equation}
    A \leftarrow A + \lambda\,{\rm diag}\left(\max(A_{[1,1]},1)\dots\max(A_{[N,N]},1)\right)
    \label{eq:damping}
\end{equation}
with a small $\lambda$ (default $10^{-6}$). This damping term guarantees that $A$ will never be rank-deficient. The maximum operator ensures a floor value, but when the overall magnitude of $A$ is large, the damping is scaled up accordingly. This damping, combined with the fact that $A$ is symmetrical, allows $A\delta x=b$ to be solved efficiently by Cholesky decomposition.

\paragraph{Joint limits.}
When a DOF reaches its bound, simply clipping its value (\autoref{eq:update_rule}) is insufficient: the other DOFs are iteratively updated with the assumption that the clipped DOF can still move in the bounded direction, preventing the solver from reaching a whole-body optimum.

To address this, we first observe that $b$ in \autoref{eq:normal_equations} is the direction of the steepest descent for each solver iteration (see proof in \autoref{app:b_steepest_descent}). Therefore, we can fix a clipped DOF by setting the corresponding entry in $b$ to 0. Correspondingly, we zero out the interaction between the clipped DOF and other DOFs in $A$. More precisely, for every clipped DOF $i$, if either
\begin{itemize}
    \item $q_i=q_i^{\rm min}$ and $b_{6+i}<0$ (i.e., $b$ pushes $q_i$ further below the lower bound), or
    \item $q_i=q_i^{\rm max}$ and $b_{6+i}>0$ (i.e., $b$ pushes $q_i$ further above the upper bound),
\end{itemize}
then we set $b_{6+i}$ to $0$. Similarly, we set the row $A_{[6+i,*]}$ and the column $A_{[*,6+i]}$ to $0$ (i.e. the clipped DOF can no longer influence or be influenced by other DOFs), except $A_{[6+i,6+i]}$, which we set to $1$ (i.e., the clipped DOF still influences itself).

\paragraph{Optimization procedure.}

The solver runs for a set maximum number of iterations. Optionally, the solver can be configured to stop early when a convergence point is reached. To do so, the user defines two thresholds: $\epsilon_{\rm pos}$ for the base position and slide DOFs, and $\epsilon_{\rm rot}$ for the base rotation and hinge DOFs. The optimization loop ends early if
\begin{equation}
    \lVert \delta p_0\rVert_\infty \leq \epsilon_{\rm pos}
    \quad\text{and}\quad
    \lVert \delta \omega_0\rVert_\infty \leq \epsilon_{\rm rot}
    \quad\text{and}\quad
    |\delta q_i| \leq \epsilon_* \text{ for every DOF $i$},
    \label{eq:convergence_condition}
\end{equation}
where the infinity norm $\lVert v \rVert_\infty$ indicates the largest absolute value in a vector $v$'s components, and $\epsilon_*$ indicates the appropriate threshold depending on the DOF type.

An independent optimization loop runs for every snapshot. However, when processing continuous sequences of snapshots (e.g., frames in a video), the initial state of a frame can be set to the solution of the previous frame to facilitate faster convergence. Otherwise, a good starting state is where the base frame is upright and at the zero position, and all DOFs are at their neutral values.

Taken together, the optimization procedure can be summarized in \autoref{alg:optimization}:
\begin{algorithm}
\caption{FlexIK optimization procedure for a single snapshot}
\label{alg:optimization}
\KwIn{observations $\mathcal{O}$, initial state $x_0$, maximum solver iterations $M$}
\KwOut{optimized state $x$}
Initialize $x \gets x_0$\;
\For{$m \gets 1$ \KwTo $M$}{
    Run forward kinematics to obtain $p_j$ and $J_j$ (\autoref{sec:forward_kinematics})\;
    Build $A$ and $b$ (\autoref{eq:normal_equations})\;
    Add damping to $A$ (\autoref{eq:damping})\;
    Fix clipped DOFs (see above)\;
    Solve for $\delta x$ by Cholesky decomposition\;
    Update the state: $x \gets x \oplus \delta x$ (\autoref{eq:update_rule})\;
    \If{\rm the condition of \autoref{eq:convergence_condition} is met}{
        \textbf{break}\;
    }
}
\textbf{return} $x$\;
\end{algorithm}

\subsection{Gradient tracking}

FlexIK can be adopted as a layer in a differentiable pipeline. For example, consider training a neural network for pose estimation. FlexIK receives the keypoints predicted by the pose model as observations, and produces a solution in DOF space $x^*: (p_0^*, R_0^*, q^*)$. This DOF-space state also provides the position $p_j^*$ for each joint $j$ solved by forward kinematics. In other words, these are the closest keypoint positions to the pose model's predictions that the biomechanically constrained skeleton can actually reach. One can then add a penalty to the pose estimation model's loss that minimizes the discrepancy between the pose model's raw predictions and its closest anatomically possible version.

Formally, let observations $\{o:(j_o, y_o, h_o)\}$ be the pose estimation model's outputs. Let $L_{\rm pose}$ be the loss function against which the pose estimation model is trained via supervised learning --- for example, $L_{\rm pose} = \lVert y_o - y_l \rVert^2 + \lambda \lVert y_o - {\rm FK}({\rm IK}(y_o)) \rVert^2$, where the first term minimizes the difference between the predicted positions $y_o$ and ground-truth labels $y_l$, and the second term minimizes, scaled by a weight $\lambda$, the difference between the predicted positions and its closest biomechanically constrained match ${\rm FK}({\rm IK}(y_o))$ produced by inverse and forward kinematics. Our problem statement is: given a gradient $\frac{\partial L_{\rm pose}}{\partial x^*} \in \mathbb{R}^{N}$ passed from the downstream loss to FlexIK through backpropagation, we wish to compute $\frac{\partial L_{\rm pose}}{\partial y_o}$ and pass it back to the pose network. The dimensionality of $\frac{\partial L_{\rm pose}}{\partial y_o}$ depends on the number of observations that the pose model produces and their dimensions (i.e., 2D or 3D).

We first consider the keypoint loss in \autoref{eq:optimization_objective}. Following the shared residual form in \autoref{sec:optimization}, we rewrite the $L_{\rm keypoints}$ term with $y_o$ as the variable instead of $p^*$ (i.e., at the point of the solution, how would the loss change if we vary $y_o$?). This gives residual and Jacobian
\begin{equation}
    r_o = y_o - h_o(p_{j_o}^*),
    \quad
    J_{f,o}=\frac{\partial h_o}{\partial p^*}J_{j_o}.
\end{equation}
From \autoref{eq:normal_equations}, we have $A = \sum_o \hat w_{o} J_f^\intercal J_f,\ b = \sum_o \hat w_{o} J_f^\intercal r_{o}$. Because $b$ is the direction of $x$'s descent during the optimization (\autoref{sec:optimization} and \autoref{app:b_steepest_descent}), $b \approx 0$ at the solution. If we vary the position $y_o$ by $\partial y_o$, only one term in $b$ corresponding to that observation would see a linear contribution from $\partial y_o$, i.e., $b$ becomes $b \approx \hat w_o J_{f,o}^\intercal\partial y_o$.

Next, we consider the neutral-DOF and upright priors in \autoref{eq:optimization_objective}, which, following \autoref{sec:optimization}, also share the form $A=wJ_f^\intercal J_f,\ b=wJ_f^\intercal r$. Since the prior terms depend only on the state of the body and not on its fit with the observations, $b$ is unchanged as $y_o$ varies. The temporal prior terms are not included in the differentiable pipeline, as downstream training procedures often treat frames as independent samples in shuffled batches.

Finally, for every clipped DOF, $A,b$ are modified in the same manner as described in \autoref{sec:optimization}. Whereas the modification in the optimization loop ensures that the FlexIK solver converges to the correct state, this modification passes the correct gradient with respect to the predicted pose across the FlexIK layer near the solution.

To accommodate this shift in $y_o$, the solver would have updated $x^*$ by $\delta x^* = A^{-1}b = A^{-1} \hat w_o J_{f,o}^\intercal\partial y_o$, so
\begin{equation}
    \frac{\partial x^*}{\partial y_o} = \hat w_o A^{-1} J_{f,o}^\intercal.
\end{equation}

During backpropagation, this can then be used to produce $\frac{\partial L_{\rm pose}}{\partial y_o}$ from the input gradient $\frac{\partial L_{\rm pose}}{\partial x^*}$:
\begin{equation}
    \frac{\partial L_{\rm pose}}{\partial y_o}
        = \left( \frac{\partial x^*}{\partial y_o}\right)^\intercal
          \frac{\partial L_{\rm pose}}{\partial x^*}
        = \hat w_o J_{f,o} A^{-1} \frac{\partial L_{\rm pose}}{\partial x^*}.
\end{equation}

\section{Results}

\subsection{Comparison with other IK libraries}

\begin{figure}[b!]
    \centering
    \includegraphics{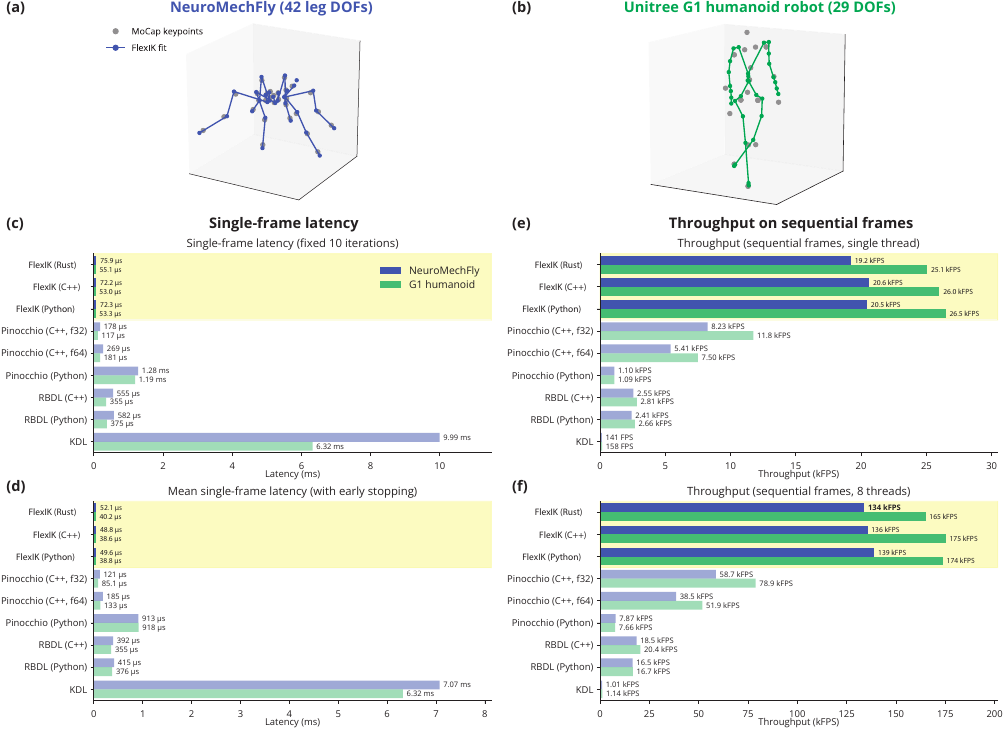}
    \caption{%
        \textbf{Performance benchmark.}
        FlexIK is compared against RBDL, Pinocchio, and KDL in \textbf{(a)} biomechanics and \textbf{(b)} robotics tasks. The single-frame latency is measured \textbf{(c)} with fixed iterations and \textbf{(d)} with early stopping upon convergence. The throughput is measured when processing continuous sequences of frames with \textbf{(e)} a single thread and \textbf{(f)} 8 threads (on an 8-core processor).
    }
    \label{fig:benchmarks}
\end{figure}

FlexIK is implemented in Rust with latency and throughput requirements in mind. To benchmark its performance, we compared FlexIK (native Rust version, Python bindings, and C++ bindings) with RBDL \cite{rbdl}, Pinocchio \cite{pinocchio}, and KDL \cite{kdl} for two tasks. The first task represents a typical use case in \textit{biomechanics} research: experimental recordings of a walking fruit fly \textit{Drosophila melanogaster} \cite{spotlight} at 330 FPS are fit to NeuroMechFly \cite{neuromechfly}, a fruit fly biomechanical model with 42 leg DOFs (\autoref{fig:benchmarks}a). The second task represents a use case in \textit{robotics}: walking kinematics from the LAFAN1 human motion capture dataset \cite{lafan1} at 30 FPS are fit to a Unitree G1 humanoid robot model \cite{g1} (\autoref{fig:benchmarks}b). We used the original LAFAN1 dataset without retargeting because IK itself serves as the retargeting solver. Parameters are tuned so that all algorithms produce similar results. We observe that FlexIK exhibits more than 2 times shorter latency, both for a fixed number of iterations (\autoref{fig:benchmarks}c) and with adaptive stopping upon early convergence (\autoref{fig:benchmarks}d). FlexIK also operates at higher throughput by more than 2-fold both with (\autoref{fig:benchmarks}e) and without (\autoref{fig:benchmarks}f) multithreading.

\subsection{Multithread scaling}

To understand how FlexIK scales using multiple threads, we conducted a weak scaling test where the total number of frames processed is varied proportionally to the number of worker threads. Splitting the sequence into several parts with small overlaps and parallelizing over the parts, we observed that FlexIK scales near-ideally up to the number of physical CPU cores with minimal performance loss due to overhead.

\begin{figure}[h]
    \centering
    \includegraphics[scale=1.2]{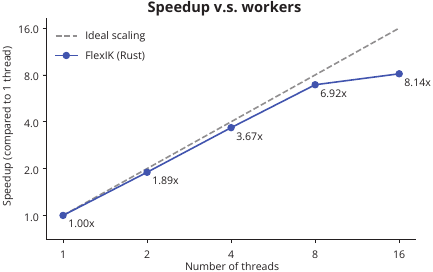}
    \caption{%
        \textbf{Multithreading scaling test.}
        The NeuroMechFly IK task is solved using variable numbers of threads on an Intel Core i9-11900K processor with 8 physical cores (16 logical threads). The ideal scaling line with no performance loss due to overhead is shown as a dashed line.
    }
    \label{fig:scaling}
\end{figure}

\subsection{IK from 2D keypoint positions}

\begin{figure}[t!]
    \centering
    \vspace{3em}
    \includegraphics{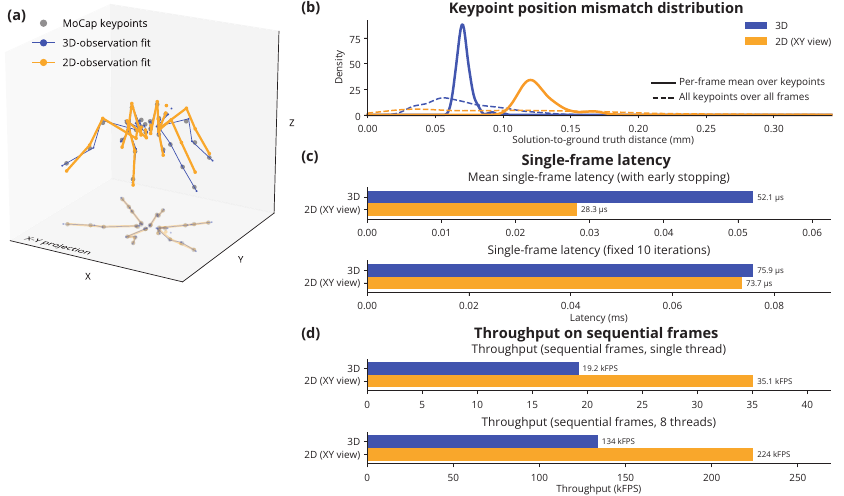}
    \caption{%
        \textbf{IK from keypoint positions observed in 2D.}
        \textbf{(a)} We performed inverse kinematics on the same observations using observed 3D positions and their X--Y projection only. In the 3D case, inverse kinematics is performed from keypoint observations (gray circles) as before, producing a fitted skeleton shown in blue. In the 2D case, the keypoint observations are first projected on the X--Y plane. Based only on those projected 2D observations (gray circles on the floor plane), FlexIK produced a best-attempt 3D skeleton shown in yellow. While this skeleton deviates from the more accurate 3D-based reconstruction, its projection on the X--Y plane shows that FlexIK has minimized the mismatch to the available 2D data.
        \textbf{(b)} The distribution of mismatch between keypoint positions solved by FlexIK and the observations based on 3D and 2D keypoints. The solid lines show the distributions of mean residuals, each averaged over all keypoints on a single frame, over a sequence of frames. The dashed lines show the flattened distributions of residuals over all keypoints and all frames. In both cases, the distance is measured between the 3D reconstruction and the 3D observations.
        \textbf{(c,d)} Model performance measured in the same metrics as \autoref{fig:benchmarks}.
    }
    \label{fig:2d}
\end{figure}

Keypoint positions in 3D typically require triangulation from multiple camera views and are not always available in MoCap datasets. IK itself can serve as an anatomically constrained way of inferring 3D positions from 2D measurements if camera placement supports this inference. Though the 2D-to-3D reconstruction problem remains degenerate and underconstrained, heuristic prior terms with well-tuned weights can empirically help resolve this ambiguity. As a case study, we repeated the NeuroMechFly fitting task using both 3D keypoint positions and their X-Y projections only (\autoref{fig:2d}a). We found that fitting to 2D data is feasible at the cost of higher residuals: the best-attempt reconstruction from 2D data alone exhibited approximately 50\%--100\% higher residual (i.e., distance to ground truth 3D observations) compared to reconstruction from 3D data (\autoref{fig:2d}b). The latency and throughput in the 2D case are similar to or better than the 3D case (\autoref{fig:2d}c,d).

\section{Limitations}

FlexIK is targeted specifically for IK problems with no analytical solution. In some cases, typically with fixed-base robotic arms, IK can be solved analytically. Many libraries implement analytical solvers for such cases: e.g., IKFast in OpenRAVE \cite{ikfast} and EAIK \cite{eaik}. FlexIK also does not address inverse dynamics and other rigid-body dynamics problems, which are well supported by libraries such as RBDL \cite{rbdl} and Pinocchio \cite{pinocchio}. When temporal smoothness priors are used, the FlexIK may fall into local minima after incorrect reconstruction on a single frame, propagating the erroneous pose to subsequent frames. This can be mitigated by detecting incorrect frames (e.g., by flagging frames where the total loss $L$ is more than 10 times higher than median) and restarting the continuous fitting sequence after those frames. Alternatively, the temporal smoothness priors can simply be disabled if smoothness constraints systematically cause stability issues, since FlexIK is fast enough that the performance gain from warm-starting is minimal. Finally, when the morphology of the target body differs from the MoCap data more drastically (e.g., animal-to-robot), more complex \textit{motion retargeting} techniques are often used to fit equivalent kinematic trajectories in more specialized use cases. These include a wide range of learning-based methods that place a greater focus on the effective consequences of motion (e.g., preservation of contacts \cite{Villegas2021}, prevention of artifacts that impede functional locomotion \cite{Araujo2025}) rather than naive positional errors. These motion retargeting approaches are also outside the scope of FlexIK.

\section*{Disclosure of AI-assisted code development}

Anthropic Claude Code (Opus 4.8--5.5) was used in the development of FlexIK. In an earlier version, the Rust core was mostly manually written with AI assistance. Based on our findings from this initial version, we rewrote FlexIK with a redesigned API, with API signature and pseudocode written manually and implementation done mostly by AI. Performance and memory optimizations were added both manually and with AI assistance. The Python and C++ bindings, comprehensive unit tests, and benchmarks were implemented by AI. AI-generated code is marked in commit messages. Claude Code was also used to check for notational consistency in this manuscript and its parity with the code.

% \vspace{3em}
\section*{Acknowledgements}
SWC acknowledges support from a Boehringer Ingelheim Fonds PhD fellowship. PR acknowledges support from a Swiss National Science Foundation (SNSF) Project Grant (207806). We thank Thomas K. C. Lam (EPFL) for testing FlexIK and Maite Azcorra (EPFL) for valuable feedback.

\clearpage
\newpage
\bibliographystyle{naturemag}
\bibliography{ref.bib}

\clearpage
\newpage
\appendix
\section{2D camera projections}
\label{app:2d_camera_projections}
\subsection{Pinhole camera}
For a pinhole camera with focal lengths $f_x, f_y$ and image centers $c_x, c_y$ (i.e. the intrinsics) and world-to-camera rotation matrix and translation vector $R_{\rm cam}, t_{\rm cam}$ (i.e. the extrinsics), let $x', y', z'$ be the coordinates of the joint in the camera frame (but in physical distances instead of pixel distances), with $z'$ representing the depth along the optical axis of the camera. Let $y_o^{\rm 3D}$ be the 3D position that is projected to the observed $y_o$. The pinhole camera model provides
\begin{align}
    h(y_o^{\rm 3D}) &= \begin{bmatrix}
        f_x x'/z' + c_x\\
        f_y y'/z' + c_y
    \end{bmatrix},\quad
    \text{where}
    \begin{bmatrix}
        x' \\ y' \\ z'
    \end{bmatrix} = R_{\rm cam} y_o^{\rm 3D} + t_{\rm cam},\\
    \frac{\partial h}{\partial y_o^{\rm 3D}} &= \begin{bmatrix}
        f_x/z' & 0 & -f_x x'/z'^2\\
        0 & f_y/z' & -f_y y'/z'^2
    \end{bmatrix} R_{\rm cam}.
\end{align}

\subsection{X-Y orthographic view}
An orthographic view along the world z axis with scale $s\in\mathbb{R}$ and offset $b\in\mathbb{R}^2$ maps
\begin{align}
    h(y_o^{\rm 3D}) &= s \begin{bmatrix}
        y_o^{\rm 3D,x}\\y_o^{\rm 3D,y}
    \end{bmatrix} + b,
    \quad\text{where $y_o^{\rm 3D,x},y_o^{\rm 3D,y},y_o^{\rm 3D,z}$ are the components of $y_o^{\rm 3D}$},\\
    \frac{\partial h}{\partial y_o^{\rm 3D}} &= \begin{bmatrix}
        s&0&0\\
        0&s&0
    \end{bmatrix}.
\end{align}

\section{Direction of the steepest descent}
\label{app:b_steepest_descent}

To show that $b$ is the direction of the steepest descent in the optimization process, we first sum up all terms from \autoref{eq:expanded_approx_loss_term}:
\begin{equation}
\begin{split}
    L(x\oplus\delta x)
    &=\sum_l l(x\oplus\delta x)\\
    &\approx \sum_l w(r^\intercal r + \delta x^\intercal J_f^\intercal J_f\,\delta x - 2\,\delta x^\intercal J_f^\intercal r)\\
      &=\sum_l wr^\intercal r 
        + \delta x^\intercal \left(\sum_l w J_f^\intercal J_f\right) \delta x
        - 2\delta x^\intercal\left(\sum_l wJ_f^\intercal r\right)\\
      &= L(x) + \delta x^\intercal A \delta x - 2\delta x^\intercal b.
\end{split}
\end{equation}
Therefore, the decrease in $L$ over an optimization step is $L(x \oplus \delta x) - L(x) = - 2\delta x^\intercal b + \delta x^\intercal A \delta x$. The second term is quadratic in $\delta x$, so we drop it under the locally linear assumption (\autoref{eq:linear_assumption}). This gives $L(x \oplus \delta x) - L(x) \approx -2\delta x\cdot b$, i.e. the decrease in loss is the greatest when $\delta x$ is parallel to $b$.

\end{document}